\documentclass[10pt,twocolumn,letterpaper]{article}
\usepackage[pagenumbers]{cvpr}

\usepackage{cuted} 

\usepackage{currfile} 

\usepackage{caption}

\renewcommand{\paragraph}[1]{\vspace{.5em}\noindent\textbf{#1}}

 \usepackage{booktabs}
\usepackage{amsmath}
\usepackage{amssymb}
\usepackage{array}
\usepackage{multirow}
\usepackage{placeins}
\usepackage{afterpage}
\usepackage{fontawesome5}
\definecolor{cvprblue}{rgb}{0.21,0.49,0.74}
\usepackage[pagebackref,breaklinks,colorlinks,allcolors=cvprblue]{hyperref}

\def\confName{CVPR}
\def\confYear{2027}

\graphicspath{{Figures/}}

\newcommand{\method}{\mbox{$\Phi$-WAM}}

\newcolumntype{L}[1]{>{\raggedright\arraybackslash}p{#1}}

\title{
\texorpdfstring{$\Phi$-WAM}{Phi-WAM}:
A Latent World Action Model 
Conditioned on Control-Relevant Transitions for Vision-Language Manipulation
}

\author{
Shuaiyang Xie$^{1}$ \quad
Jingyi Zhang$^{2}$ \quad
Yuxi Wang$^{1}$\thanks{Corresponding author.} \quad
He Guan$^{3}$\\[2pt]
Xiuze Xia$^{1}$ \quad
Mingren Jia$^{1}$ \quad
Junyu Dong$^{1}$\\[6pt]
{\normalsize
$^{1}$Ocean University of China \quad
$^{2}$University of Science and Technology of China}\\[2pt]
{\normalsize $^{3}$five-ages}\\[4pt]
{\small\ttfamily
\href{mailto:shuaiyangxie@stu.ouc.edu.cn}{shuaiyangxie@stu.ouc.edu.cn}\quad
\href{mailto:yuxiwang93@gmail.com}{yuxiwang93@gmail.com}}
}

\begin{document}

\maketitle

\begin{strip}
  \centering
  \includegraphics[width=\textwidth]{teaser.pdf}
  \captionsetup{hypcap=false}
  \captionof{figure}{
\textbf{Overview of \method{}.}
Unlike pixel-space WAMs that reconstruct future images and representation-space WAMs that predict generic future latent representations, \textbf{\method{}} predicts future latent representations conditioned on control-relevant transition specifications, emphasizing robot motion and interactions with task-relevant objects. An evidence-calibrated action module then selectively incorporates these predictions into action generation while preserving current observations as the primary control pathway.
}
  \label{fig:paradigm_comparison}
\end{strip}

\begin{abstract}
World Action Models (WAMs) have demonstrated the effectiveness of future scene prediction for robotic manipulation. However, existing WAMs predict either pixel-level futures or generic latent representations, both of which may contain control-irrelevant information, such as background and illumination changes. Moreover, predicted futures may deviate from actual outcomes under occlusion, contact ambiguity, and distribution shifts, potentially misleading action generation. We argue that effective robotic foresight requires addressing both what to predict and how predicted futures should influence action generation. To this end, we propose \textbf{\method{}}, a latent world action model that integrates control-relevant future prediction with evidence-calibrated action generation. Specifically, a vision-language model predicts control-relevant latent transition specifications from current observations and language instructions, guiding a latent world model to predict future representations aligned with the next action chunk without RGB reconstruction. An evidence-calibrated action module preserves current-observation representations as the primary control pathway while selectively incorporating predicted future evidence through a consistency-supervised residual gate. Experiments on LIBERO, LIBERO-Plus Long, and real-world manipulation tasks demonstrate strong in-distribution performance and out-of-distribution generalization, with particularly clear gains under distribution shifts and challenging long-horizon, contact-sensitive manipulation.
\par\smallskip\noindent\faGlobe\ \textbf{Project Page:} \href{https://phi-wam.netlify.app/}{https://phi-wam.netlify.app/}
\end{abstract}

\section{Introduction}
Vision-Language-Action (VLA) models have demonstrated strong capabilities in robotic manipulation by mapping visual observations and language instructions to executable actions~\cite{brohan2023rt1,zitkovich2023rt2,kim2024openvla,black2024pi0,black2025pi05}. World Action Models (WAMs) extend this paradigm by incorporating future scene prediction into policy learning, enabling robots to anticipate interaction outcomes and support long-horizon manipulation~\cite{chen2026lawam,kim2026cosmospolicy,shen2025videovla,ye2026dreamzero}. Existing WAMs broadly follow two paradigms. Pixel-space methods predict future images~\cite{zhang2025upvla,zhao2025cotvla} or videos~\cite{cheang2024gr2,du2023unipi,finn2016deepvisualforesight,ye2026dreamzero}, providing explicit visual foresight but incurring substantial computational costs from reconstructing entire scenes~\cite{li2026lawa,yuan2026fastwam}. 
Representation-space methods instead predict future latent features~\cite{sun2026vlajepa,wang2026repwam,chen2026lawam}, avoiding explicit RGB reconstruction. However, these representations may still encode redundant scene variations without explicitly prioritizing changes relevant to robot control~\cite{nilaksh2026semantics,jiang2026rewam}. We argue that effective manipulation primarily depends on the robot's motion and its interactions with task-relevant objects. This motivates \emph{control-conditioned future prediction}, which emphasizes these control-relevant dynamics rather than unrestricted scene evolution.

Beyond \emph{what to predict}, another important question is \emph{how predicted futures should influence action generation}. Unlike current observations, which provide direct evidence of the environment, predicted future representations are model-generated estimates that may deviate from actual outcomes. Such discrepancies can arise from occlusion, ambiguous contact dynamics, or distribution shifts~\cite{wang2026worldmodelsurvey}, potentially misleading downstream control. This is particularly challenging in long-horizon manipulation, where inaccurate predictions can affect subsequent actions and interactions. Prior model-based control methods have highlighted the importance of accounting for model errors~\cite{chua2018pets,janner2019mbpo,yu2020mopo}, while recent WAMs explore different strategies for incorporating future information into policies~\cite{yuan2026fastwam,zhao2026fasterwam,zhu2026prowam}. These observations suggest that effective foresight requires more than accurate future prediction: policies should preserve grounded observations as the primary control pathway while adaptively regulating the influence of predicted futures rather than treating them as uniformly reliable.

Motivated by these observations, we propose \textbf{\method{}}, a latent world action model that integrates control-relevant future prediction with evidence-calibrated action generation, as illustrated in Fig.~\ref{fig:paradigm_comparison}. First, \method{} learns control-relevant latent transition specifications from paired video observations by separating control-irrelevant visual variations from residual changes associated with robot control. These specifications provide compact descriptions of intended scene transitions and serve as supervision for VLM training. The VLM then learns to predict these specifications from the current observation and language instruction, conditioning a latent world model to generate future representations aligned with the endpoint of the next action chunk, which emphasize robot motion and interactions with task-relevant objects. Second, we introduce an evidence-calibrated action module that preserves current-observation representations as the primary control pathway and selectively incorporates predicted future representations through a residual gate. The gate is supervised by teacher--student future-feature consistency, encouraging greater influence from consistent predictions while suppressing less consistent ones. Together, these components enable \method{} to anticipate control-relevant scene evolution and adaptively leverage predictive evidence for action generation.

We evaluate \method{} on LIBERO~\cite{liu2023libero} and LIBERO-Plus Long~\cite{fei2025liberoplus}, covering both in-distribution manipulation and out-of-distribution generalization. \method{} achieves strong performance across these settings, including state-of-the-art zero-shot generalization on LIBERO-Plus Long under the third-person-only observation setting. Real-world experiments further demonstrate improved success rates across three manipulation tasks involving multi-stage coordination and contact-sensitive interactions. Ablation studies validate the complementary benefits of control-conditioned future prediction and evidence-calibrated fusion, while gate reliability analysis supports adaptive regulation of predictive evidence. Our contributions are summarized as follows:

\begin{itemize} 
    \item We propose \textbf{\method{}}, a latent world action model that leverages control-relevant latent transition specifications for action-chunk-aligned future prediction in latent representation space.

    \item We introduce an evidence-calibrated action module that selectively incorporates predicted future representations through a consistency-supervised residual gate.

    \item Extensive simulation and real-world experiments demonstrate strong manipulation performance and generalization, supported by ablations of the proposed components.
\end{itemize}

\begin{figure*}[t]
  \centering
  \includegraphics[width=\textwidth]{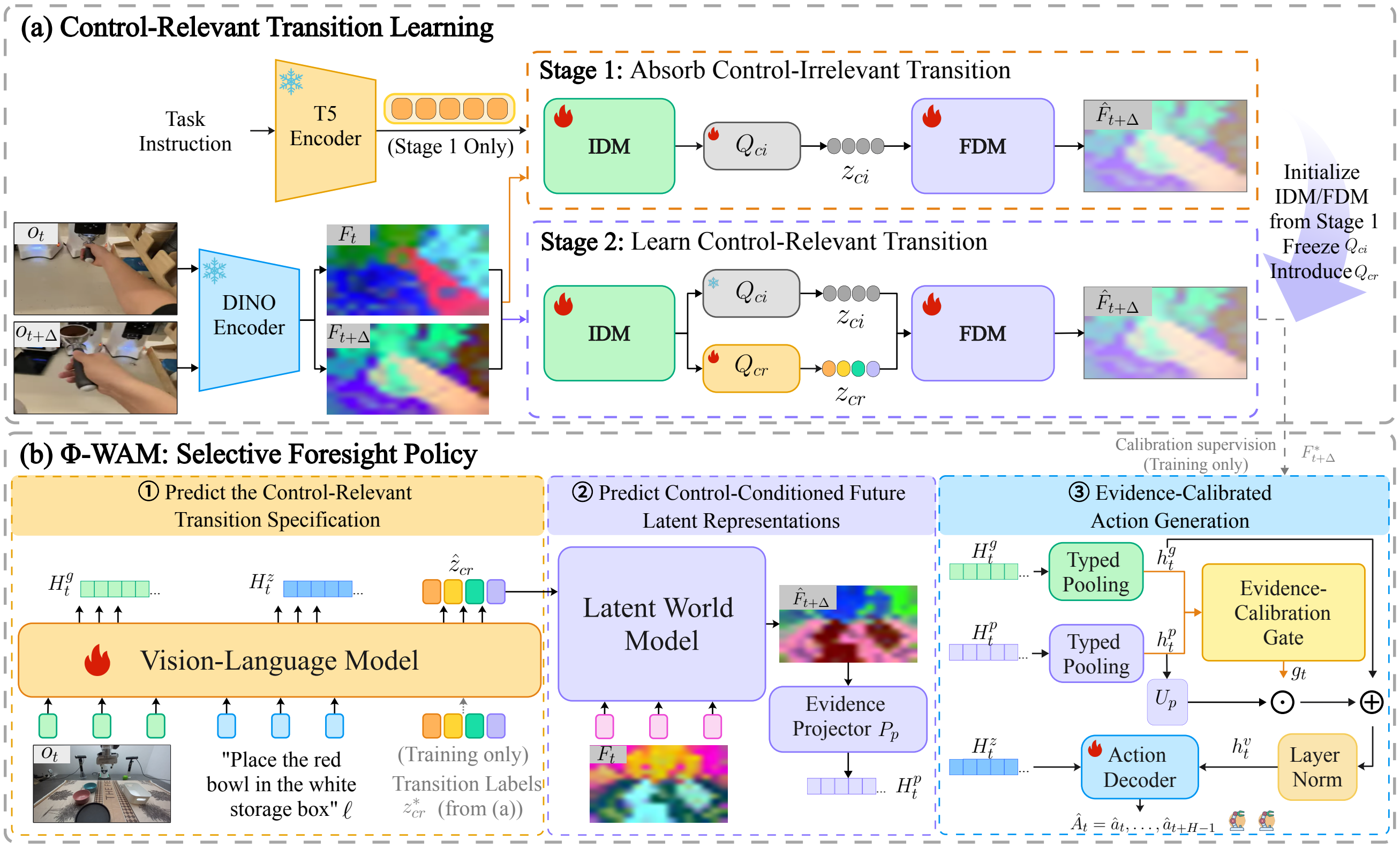}
  \caption{
\textbf{Architecture of \method{}.}
\textbf{(a) Control-Relevant Transition Learning.}
Stage 1 learns control-irrelevant transition representations, while Stage 2 freezes the auxiliary quantizer and learns control-relevant latent transition specifications from paired observations.
\textbf{(b) Selective Foresight Policy.}
Given the current observation and language instruction, the VLM predicts a control-relevant latent transition specification that guides a latent world model to predict future representations aligned with the next action chunk.
An evidence-calibrated action module then selectively integrates these predictions through a consistency-supervised residual gate while preserving current-observation representations as the primary control pathway, enabling closed-loop action generation.
}
  \label{fig:framework}
\end{figure*}

\section{Related Works}

\paragraph{Video-Based Latent Action Learning.}
Vision-Language-Action (VLA) models map visual observations and language instructions to robot actions, typically relying on large-scale action-annotated demonstrations~\cite{black2024pi0,black2025pi05,ghosh2024octo,kim2024openvla,zitkovich2023rt2}. To leverage human and robot videos without action labels, recent methods learn latent representations of visual transitions~\cite{xiong2021learningbywatching}. LAPA~\cite{ye2024lapa} extracts discrete latent actions from observation pairs for policy supervision, while UniVLA~\cite{bu2025univla} learns task-centric latent actions through a two-stage framework that disentangles task-relevant dynamics from extraneous visual changes. LiLa-WAM~\cite{yang2026lilawam} further explores compact latent reasoning with visual transition tokens. These works establish video-derived latent actions as transferable supervision for robotic control. 
Motivated by these advances, \method{} employs control-relevant latent transitions as task-conditioned specifications for future representation prediction, extending their role beyond intermediate action supervision to control-conditioned future consequence modeling.

\paragraph{World Action Models for Robotic Manipulation.}
World Action Models (WAMs) leverage predictive world representations to improve robotic manipulation~\cite{shen2026worldactionsurvey,wang2026wam}. Pixel-space approaches generate future images or videos as visual guidance for control. CoT-VLA~\cite{zhao2025cotvla} predicts visual subgoals, while DreamZero~\cite{ye2026dreamzero}, $\tau_0$-WM~\cite{zhou2026tau0wm}, and ViPRA~\cite{routray2025vipra} exploit video prediction for action generation. Representation-space approaches instead model future states or visual features without explicitly reconstructing RGB observations. VLA-JEPA~\cite{sun2026vlajepa}, JEPA-WAM~\cite{lin2026jepawam}, Rep-WAM~\cite{wang2026repwam}, and LaWAM~\cite{chen2026lawam} explore latent predictive modeling, while La-JEPA~\cite{clemente2026lajepa} couples future-feature learning with compact action prediction. Recent works further emphasize the alignment of predictive representations with robot control: DC-WAM~\cite{ji2026dcwam} prioritizes interaction dynamics, ReWAM~\cite{jiang2026rewam} shapes representations through action supervision, and ARPS~\cite{gu2026arps} learns action-readable predictive states. DELE-w0.5~\cite{lei2026dele} directly relates compact future latent states to action generation. Distinct from these approaches, \method{} conditions future representation prediction on control-relevant latent transition specifications and selectively incorporates predictive evidence through a consistency-supervised residual gate while preserving current-observation representations as the primary control pathway.

\paragraph{Reliability-Aware Predictive Conditioning.}
Beyond what to predict, an important challenge is how predicted future information should influence robotic control. Prior model-based reinforcement learning studies investigate the impact of model uncertainty and prediction errors on policy optimization~\cite{chua2018pets,janner2019mbpo,yu2020mopo}. Recent WAMs explore different strategies for utilizing future information. Fast-WAM~\cite{yuan2026fastwam} removes explicit future generation at inference, while Enfold~\cite{zeng2026enfold} distills future-generative computation into current-observation representations. In contrast, Faster-WAM~\cite{zhao2026fasterwam} preserves inference-time future conditioning through sparse feature interaction. ProWAM~\cite{zhu2026prowam} adaptively modulates imagined future information according to execution progress. However, predicted futures may deviate from actual outcomes under occlusion, contact ambiguity, or distribution shifts, potentially misleading action generation. Rather than conditioning future utilization on execution progress or discarding future prediction, \method{} retains grounded current-observation representations as the primary control pathway and selectively incorporates predicted future evidence through a residual gate supervised by teacher--student future-feature consistency.

\section{Method}

\subsection{Overview}

Given a visual observation $o_t$ and language instruction $\ell$, \method{} predicts control-conditioned future latent representations to guide the generation of a continuous action chunk $\hat{A}_t=\{\hat{a}_t,\ldots,\hat{a}_{t+H-1}\}$. As illustrated in Fig.~\ref{fig:framework}, our framework comprises control-relevant transition learning and a selective foresight policy. First, a two-stage learning scheme extracts control-relevant latent transition specifications from paired video observations. The VLM then predicts a control-relevant latent transition specification $\hat{z}_{cr}$ from current inputs, conditioning a latent world model to predict future representations $\hat{F}_{t+\Delta}$, where $\Delta=H-1$ aligns the prediction with the action-chunk endpoint. An evidence-calibrated residual gate selectively incorporates these future representations into current-observation features for action generation. Future observations provide supervision during training but are not required at inference.

\subsection{Control-Relevant Transition Learning}

Visual transitions often entangle control-relevant dynamics with irrelevant scene variations, making it difficult to extract informative specifications for future prediction. To obtain compact control-relevant latent transition specifications, we build on the two-stage learning scheme of UniVLA~\cite{bu2025univla}, as illustrated in Fig.~\ref{fig:framework}(a). Given paired observations $(o_t,o_{t+\Delta})$, a frozen DINO encoder extracts $F_t$ and $F_{t+\Delta}$. An inverse dynamics model (IDM) encodes the observed transition, while a forward dynamics model (FDM) reconstructs future features conditioned on the current features and quantized transition codes.

In Stage 1, task instructions provide high-level semantic guidance, encouraging the capacity-limited auxiliary quantizer $Q_{ci}$ to capture complementary visual variations, such as background changes and camera motion, yielding $z_{ci}$. In Stage 2, we initialize the IDM and FDM from Stage 1 and freeze $Q_{ci}$ and its query branch. A new quantizer $Q_{cr}$ learns residual transition information associated with robot control, producing the control-relevant specification $z_{cr}$. Both stages employ VQ-VAE-based quantization and future-feature reconstruction objectives:
\begin{equation}
\mathcal L_{\mathrm{CRT}}
=
\mathcal L_{\mathrm{quant}}
+
\mathcal L_{\mathrm{representations}}.
\label{eq:crt_objective}
\end{equation}
Here $\mathcal L_{\mathrm{quant}}$ denotes the vector-quantization objective, and $\mathcal L_{\mathrm{representations}}$ supervises FDM predictions against the DINO features of the observed future. This objective is optimized separately from downstream policy learning.

\subsection{Control-Conditioned Future Latent Prediction}

A control-relevant transition specification describes the intended local change but does not explicitly encode its spatial consequences. Moreover, future observations are unavailable during action execution. We therefore predict the transition specification from current inputs and expand it into future latent representations, as illustrated in Fig.~\ref{fig:framework}(b).

\paragraph{Predicting the transition specification.}
After two-stage training, the frozen Stage-2 IDM and quantizer $Q_{cr}$ extract teacher transition specifications $z_{cr}^*$ from paired observations. These specifications supervise the VLM to autoregressively predict $\hat z_{cr}$ from the current observation $o_t$ and language instruction $\ell$. The objective is:
\begin{equation}
\mathcal L_{\mathrm{spec}}
=
-\frac{1}{K}
\sum_{j=1}^{K}
\log p_\theta
\left(
z_{cr,j}^*
\mid
o_t,\ell,z_{cr,<j}^*
\right),
\label{eq:spec_objective}
\end{equation}
where $K$ denotes the number of discrete transition tokens. The predicted token indices are mapped to their corresponding $Q_{cr}$ codebook embeddings for subsequent world-model conditioning. We denote this quantized specification by $\hat z_{cr}$. The VLM hidden states additionally provide grounded-evidence tokens $H_t^g$ and latent-transition states $H_t^z$ for action generation.

\paragraph{Predicting future latent representations.}
We reuse the pretrained Stage-2 FDM as a frozen latent world model $W_\omega$. To focus downstream prediction on control-relevant transitions, the control-irrelevant code $z_{ci}$ is set to zero. Conditioned on $F_t$ and $\hat z_{cr}$, the model predicts future latent representations:
\begin{equation}
\hat F_{t+\Delta}
=
W_\omega(F_t,\hat z_{cr}),
\qquad
H_t^p=P_p(\hat F_{t+\Delta}).
\label{eq:future_prediction}
\end{equation}
Here $W_\omega(F_t,z)$ denotes the Stage-2 FDM evaluated with $z_{ci}=0$. The predicted representation $\hat F_{t+\Delta}$ corresponds to the endpoint of the next action chunk and is generated directly in feature space without reconstructing future RGB images. A trainable evidence projector $P_p$ converts it into predictive-evidence tokens $H_t^p$ for subsequent action generation. While $W_\omega$ remains frozen, the VLM and $P_p$ are optimized during downstream policy learning.

\subsection{Evidence-Calibrated Action Generation}

Although the latent world model provides predictive foresight, its future representations may deviate from actual outcomes under occlusion, contact ambiguity, or distribution shifts. Unconditionally incorporating such predictions can therefore mislead action generation. We preserve grounded evidence from the current observation as the primary pathway and selectively incorporate predictive evidence through a consistency-supervised residual gate.

\paragraph{Selective fusion of grounded and predictive evidence.}
The grounded and predictive tokens are independently aggregated as $h_t^g=\operatorname{Pool}_g(H_t^g+e_g)$ and $h_t^p=\operatorname{Pool}_p(H_t^p+e_p)$, where $e_g$ and $e_p$ are learned type embeddings. A vector-valued gate regulates the contribution of predictive evidence:
\begin{equation}
\begin{aligned}
g_t
&=
\sigma\!\left(M_g([h_t^g\|h_t^p])\right),\\
h_t^v
&=
\operatorname{LN}\!\left(
h_t^g+g_t\odot U_p(h_t^p)
\right).
\end{aligned}
\label{eq:evidence_fusion}
\end{equation}
Here $M_g$ denotes the gating network, $U_p$ projects predictive evidence into the grounded feature space, and $\odot$ denotes element-wise multiplication. The fused representation $h_t^v$ and VLM latent-transition states $H_t^z$ are passed to the action decoder to generate a continuous action chunk $\hat A_t$.

\paragraph{Consistency-supervised gate calibration.}
Action supervision alone does not explicitly teach the gate when to discount unreliable predictive evidence. We therefore introduce a calibration objective based on teacher–student future-feature consistency. During training, the frozen Stage-2 IDM and $Q_{cr}$ extract teacher transition specifications $z_{cr}^*$ from paired observations. The same frozen latent world model produces teacher future representations $F^*_{t+\Delta}=W_\omega(F_t,z_{cr}^*)$ and student future representations $\hat F_{t+\Delta}=W_\omega(F_t,\hat z_{cr})$, with $z_{ci}=0$ in both branches. Their discrepancy determines the gate calibration target:
\begin{equation}
\begin{aligned}
e_t &=
\frac{1}{N_f C}
\sum_{i=1}^{N_f}
\left\|
\hat{F}_{t+\Delta,i}
-
\operatorname{sg}(F^*_{t+\Delta,i})
\right\|_2^2,\\
r_t^* &=
g_{\min}+(g_{\max}-g_{\min})
\exp\left(-\frac{\operatorname{sg}(e_t)}{\tau}\right),\\
\mathcal{L}_{\mathrm{cal}}
&=\operatorname{MSE}(g_t,r_t^*\mathbf{1}).
\end{aligned}
\label{eq:consistency_calibration}
\end{equation}
Here $N_f$ and $C$ denote the numbers of spatial feature positions and feature channels, respectively. The discrepancy $e_t$ measures the element-wise mean squared error between student- and teacher-conditioned future representations. The operator $\operatorname{sg}$ denotes stop-gradient, while $g_{\min}$ and $g_{\max}$ bound the calibration target and $\tau$ controls its sensitivity. 
In our experiments, we set $g_{\min}=0.2$, $g_{\max}=0.9$, and $\tau=0.25$. Greater teacher--student consistency produces a larger target gate value, encouraging stronger incorporation of predictive evidence, whereas lower consistency reduces its contribution.

\paragraph{Policy optimization and inference.}
The downstream policy is jointly optimized with
\begin{equation}
\mathcal L_{\mathrm{policy}}
=
\mathcal L_{\mathrm{act}}
+
\lambda_{\mathrm{spec}}\mathcal L_{\mathrm{spec}}
+
\lambda_{\mathrm{cal}}\mathcal L_{\mathrm{cal}},
\label{eq:policy_objective}
\end{equation}
where $\mathcal L_{\mathrm{act}}$ is the $\ell_1$ loss on predicted action chunks, and $\lambda_{\mathrm{spec}}$ and $\lambda_{\mathrm{cal}}$ balance the auxiliary objectives. At inference, future observations, teacher transition specifications, and teacher future representations are not required. The VLM predicts $\hat z_{cr}$ from current inputs, the latent world model generates $\hat F_{t+\Delta}$, and the learned gate selectively incorporates predictive evidence for action generation.

\newcommand{\simulationresulttableone}{\begin{table}[t]
\centering
\captionof{table}{
\textbf{LIBERO experimental results.}
We report success rates (\%) across four LIBERO suites. Best results are shown in \textbf{bold}, and second-best results are \underline{underlined}.
}
\label{tab:libero_long}
\footnotesize
\setlength{\tabcolsep}{0pt}
\renewcommand{\arraystretch}{0.94}
\begin{tabular*}{\columnwidth}{@{\extracolsep{\fill}}lccccc@{\hspace{3pt}}}
\toprule
Model & Spatial & Object & Goal & Long & Average \\
\midrule
OpenVLA~\cite{kim2024openvla} & 84.7 & 88.4 & 79.2 & 53.7 & 76.5 \\
LAPA~\cite{ye2024lapa} & 73.8 & 74.6 & 58.8 & 55.4 & 65.7 \\
UniVLA~\cite{bu2025univla} & 96.5 & 96.8 & 95.6 & 92.0 & 95.2 \\
GR00T-N1~\cite{nvidia2025grootn1} & 94.4 & 97.6 & 93.0 & 90.6 & 93.9 \\
$\pi_0$~\cite{black2024pi0} & 96.8 & 98.8 & 95.8 & 85.2 & 94.2 \\
$\pi_{0.5}$~\cite{black2025pi05} & \underline{98.8} & 98.2 & \underline{98.0} & 92.4 & 96.9 \\
OpenVLA-OFT~\cite{kim2025openvlaoft} & 97.6 & 98.4 & 97.9 & 94.5 & 97.1 \\
X-VLA~\cite{zheng2026xvla} & 98.2 & 98.6 & 97.8 & \textbf{97.6} & \underline{98.1} \\
CoT-VLA~\cite{zhao2025cotvla} & 87.5 & 91.6 & 87.6 & 69.0 & 81.1 \\
WorldVLA~\cite{worldvla} & 87.6 & 96.2 & 83.4 & 60.0 & 81.8 \\
Motus~\cite{bi2026motus} & 96.8 & \underline{99.8} & 96.6 & \textbf{97.6} & 97.7 \\
Fast-WAM~\cite{yuan2026fastwam} & 98.2 & \textbf{100.0} & 97.0 & 95.2 & 97.6 \\
VLA-JEPA~\cite{sun2026vlajepa} & 96.2 & 99.6 & 97.2 & 95.8 & 97.2 \\
\textbf{\method{} (Ours)}
& $\boldsymbol{99.2}_{\pm 0.3}$
& $99.0_{\pm 0.5}$
& $\boldsymbol{98.8}_{\pm 0.2}$
& \underline{$97.0_{\pm 0.2}$}
& $\boldsymbol{98.5}_{\pm 0.2}$ \\
\bottomrule
\end{tabular*}
\end{table}
}

\newcommand{\simulationresulttabletwo}{\begin{table}[t]
\centering
\captionof{table}{
\textbf{LIBERO-Plus Long experimental results.}
Zero-shot success rates (\%) under matched third-person observations. Best results are shown in \textbf{bold}, and second-best results are \underline{underlined}.
}
\label{tab:libero_plus}
\footnotesize
\setlength{\tabcolsep}{0pt}
\renewcommand{\arraystretch}{0.96}
\begin{tabular*}{\columnwidth}{@{\extracolsep{\fill}}lcccccccr@{}}
\toprule
Method & Cam. & Rob. & Lang. & Light & Back. & Noise & Lay. & Total \\
\midrule
OpenVLA~\cite{kim2024openvla}
& 0.0 & 3.0 & 22.2 & 10.6 & 19.4 & 17.6 & 28.3 & 14.3 \\
OpenVLA-OFT$_w$~\cite{fei2025liberoplus}
& \textbf{6.2} & 43.8 & \underline{77.3} & 46.0 & \underline{90.7} & \textbf{43.0} & \underline{72.0} & \underline{52.2} \\
NORA~\cite{nora}
& 1.2 & 39.4 & 64.0 & 30.3 & 54.0 & 15.1 & 59.5 & 36.3 \\
WorldVLA~\cite{worldvla}
& 0.0 & 12.2 & 20.6 & 20.4 & 1.7 & 1.6 & 4.4 & 8.2 \\
UniVLA~\cite{bu2025univla}
& 1.9 & \textbf{53.2} & 64.2 & \underline{65.7} & 74.4 & \underline{25.4} & 16.4 & 39.9 \\
VLANeXt~\cite{wu2026vlanext}
& -- & -- & -- & -- & -- & -- & -- & 50.9 \\
\midrule
\textbf{\method{} (Ours)}
& \underline{5.3} & \underline{52.2} & \textbf{91.6} & \textbf{74.1} & \textbf{91.0} & 22.3 & \textbf{77.2} & \textbf{55.0} \\
\bottomrule
\end{tabular*}
\end{table}
}

\section{Experiments}

We conduct extensive experiments in simulation and the real world to answer three questions: (1) Does control-conditioned latent foresight improve manipulation performance and zero-shot generalization under distribution shifts? (2) Can selective foresight support challenging real-world manipulation involving multi-stage coordination and contact-sensitive interactions? (3) How do control-conditioned future prediction and evidence-calibrated action generation contribute to the overall performance?

\subsection{Implementation Details}

\paragraph{Model Architecture.}
We adopt a 7B Prismatic VLM with DINOv2 ViT-L/14 and SigLIP ViT-So400M/14 visual encoders and a Llama-2 language backbone. A frozen DINOv2 ViT-B/14-reg encoder extracts spatial features for latent transition learning and future representation prediction. We use four transition tokens with a 16-entry, 128-dimensional codebook and an action horizon of $H=12$.

\paragraph{Training Strategy.}
We first train a two-stage latent transition model on paired observations from human and robot videos to obtain control-relevant latent transition specifications. The trained Stage-2 IDM and quantizer then provide these specifications as supervision for VLM pretraining, enabling the VLM to predict them from current observations and language instructions. During downstream fine-tuning on robot demonstrations, we adapt the VLM using LoRA and jointly optimize the evidence projector, calibration gate, and action decoder for continuous action generation. The pretrained FDM remains frozen as the latent world model, while teacher transition specifications and future representations provide auxiliary supervision for transition prediction and gate calibration. Further implementation details are provided in the supplementary material.

\simulationresulttableone

\afterpage{\begin{figure*}[t]
  \centering
  \includegraphics[width=0.9\textwidth]{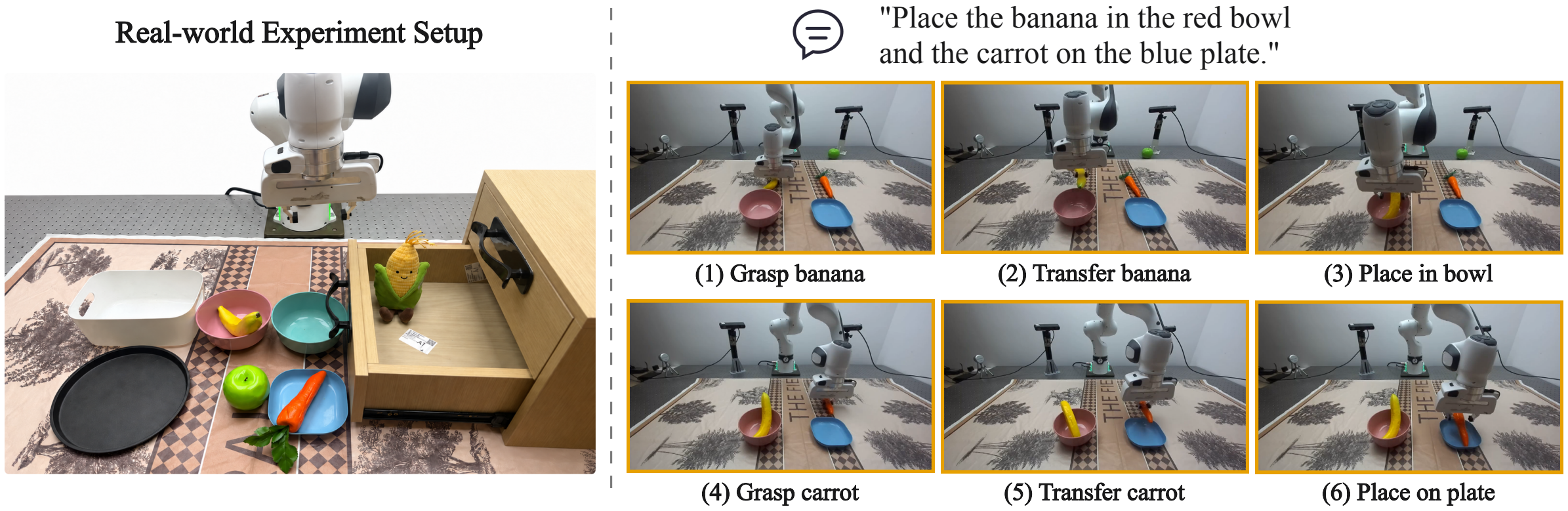}
  \caption{
  \textbf{Real-world experimental setup and task execution.}
\textbf{Left:} Physical robot setup and task objects. \textbf{Right:} Sequential execution of the Compositional Placement task, involving placing a banana in the red bowl and a carrot on the blue plate.}
  \label{fig:real_setup}
\end{figure*}}

\subsection{Simulation Experiments}

\paragraph{Benchmarks.}
We evaluate \method{} on two simulation benchmarks: LIBERO~\cite{liu2023libero} and LIBERO-Plus~\cite{fei2025liberoplus}. LIBERO comprises four task suites (Spatial, Object, Goal, and Long), evaluating spatial reasoning, object generalization, goal understanding, and long-horizon manipulation, respectively. Each suite contains 10 manipulation tasks, with 50 demonstrations per task. To further evaluate zero-shot generalization, we use LIBERO-Plus, which introduces seven distribution shifts: Camera, Robot, Language, Light, Background, Noise, and Layout. We focus on the challenging LIBERO-Plus Long setting, where policies trained on LIBERO Long are evaluated zero-shot under these distribution shifts with third-person RGB observations and language instructions.

\paragraph{Evaluation Protocol.}
For LIBERO, we evaluate each of the 10 tasks over 50 episodes, yielding 500 episodes per suite. For \method{}, we report mean success rates and standard errors across three random seeds. For LIBERO-Plus Long, policies are evaluated zero-shot using third-person RGB observations, without additional fine-tuning on perturbed tasks. Following the official evaluation protocol, we conduct one rollout for each of the 2,519 perturbed task instances. The overall success rate is computed as the micro-average across all instances, with 419 Camera, 393 Robot, 383 Language, 274 Light, 289 Background, 449 Noise, and 312 Layout instances.

\afterpage{\afterpage{\begin{table}[t]
\centering
\caption{
\textbf{Real-world manipulation results.}
We report success rates (\%) across three tasks,
with 30 evaluation trials per task.
Best results are shown in \textbf{bold}.
}
\label{tab:realworld}
\setlength{\tabcolsep}{4pt}
\small
\begin{tabular*}{\columnwidth}{@{\extracolsep{\fill}}lcccc@{}}
\toprule
Method
& Single
& Compos.
& Drawer
& Average \\
\midrule
$\pi_{0.5}$  & 60.0 & 46.7 & 33.3 & 46.7 \\
UniVLA       & 53.3 & 40.0 & 26.7 & 40.0 \\
Fast-WAM     & 56.7 & 43.3 & 36.7 & 45.6 \\
VLA-JEPA     & 66.7 & 60.0 & 40.0 & 55.6 \\
\midrule
\textbf{\method{} (Ours)}
& \textbf{83.3}
& \textbf{76.7}
& \textbf{66.7}
& \textbf{75.6} \\
\bottomrule
\end{tabular*}
\end{table}}}

\paragraph{Baselines.}
We compare \method{} with representative VLA and WAM methods. For LIBERO, OpenVLA~\cite{kim2024openvla} autoregressively predicts discrete action tokens from pretrained VLM representations. LAPA~\cite{ye2024lapa} and UniVLA~\cite{bu2025univla} leverage video-derived latent actions for policy learning, while $\pi_0$~\cite{black2024pi0}, $\pi_{0.5}$~\cite{black2025pi05}, GR00T-N1~\cite{nvidia2025grootn1}, and X-VLA~\cite{zheng2026xvla} employ generative action prediction. OpenVLA-OFT~\cite{kim2025openvlaoft} improves action prediction through efficient fine-tuning and action chunking. Among WAM-based methods, CoT-VLA~\cite{zhao2025cotvla} predicts future images as visual subgoals, and WorldVLA~\cite{worldvla} jointly models future observations and actions. Motus~\cite{bi2026motus} unifies latent world and action modeling, Fast-WAM~\cite{yuan2026fastwam} leverages video co-training without test-time future generation, and VLA-JEPA~\cite{sun2026vlajepa} learns predictive dynamics through latent representation modeling. For LIBERO-Plus Long, we additionally compare against OpenVLA-OFT$_w$~\cite{fei2025liberoplus}, which excludes wrist observations, NORA~\cite{nora}, a lightweight VLA with efficient action tokenization, and VLANeXt~\cite{wu2026vlanext}, which improves VLA performance through systematic architectural and training design. Baseline results follow published evaluations.

\simulationresulttabletwo

\paragraph{Results.}
As shown in Table~\ref{tab:libero_long}, \method{} achieves the highest average success rate of 98.5\% across four LIBERO suites, outperforming the strongest baseline, X-VLA, by 0.4 percentage points. It obtains the best results on LIBERO Spatial and Goal, while X-VLA and Motus share the highest LIBERO Long score of 97.6\%. Furthermore, as shown in Table~\ref{tab:libero_plus}, \method{} achieves state-of-the-art zero-shot performance of 55.0\% on LIBERO-Plus Long, exceeding OpenVLA-OFT$_w$ by 2.8 percentage points. Notably, \method{} outperforms UniVLA, our underlying baseline, by 15.1 percentage points. It also achieves the best results under Language (91.6\%), Light (74.1\%), Background (91.0\%), and Layout (77.2\%) shifts. These results demonstrate the effectiveness of control-conditioned latent foresight for long-horizon manipulation and generalization under distribution shifts.

\subsection{Real-World Experiments}

\paragraph{Real-World Manipulation Task Design.}
We design three real-world manipulation tasks with increasing complexity to evaluate \method{} under diverse interaction requirements. (1) \textit{Single-Stage Placement} requires placing a red bowl into a white storage box, evaluating basic object grounding and precise pick-and-place manipulation. (2) \textit{Compositional Placement} requires placing a banana into a red bowl, followed by a carrot onto a blue plate, testing compositional instruction following, sequential coordination, and object re-grounding. (3) \textit{Drawer--Bowl Sequence} requires placing a corn toy into a drawer, closing the drawer, and subsequently placing a blue bowl onto a black plate, challenging long-horizon planning, articulated interaction, and contact-sensitive control. We vary object positions, target locations, occlusions, and scene layouts to increase task diversity. Fig.~\ref{fig:real_setup} illustrates the experimental setup and a representative manipulation sequence.

\paragraph{Baselines and Evaluation Protocol.}
We compare \method{} against four representative methods: $\pi_{0.5}$~\cite{black2025pi05}, UniVLA~\cite{bu2025univla}, Fast-WAM~\cite{yuan2026fastwam}, and VLA-JEPA~\cite{sun2026vlajepa}. All methods are fine-tuned using the same 50 teleoperated demonstrations per task, third-person RGB observations, and language instructions. We evaluate each task over 30 trials with identical initialization distributions, perturbations, and success criteria, reporting the task success rate.

\afterpage{\afterpage{\begin{figure}[t]
  \centering
  \includegraphics[height=0.58\linewidth,keepaspectratio]{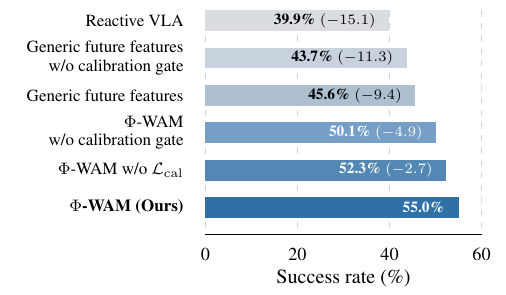}
  \caption{
  \textbf{Ablation of control-conditioned foresight and calibration gating.}
  Success rates on LIBERO-Plus Long. Parenthesized values indicate absolute performance drops in percentage points relative to \method{}.
  }
  \label{fig:future_coupling}
\end{figure}\begin{figure}[t]
  \centering
  \includegraphics[width=\linewidth]{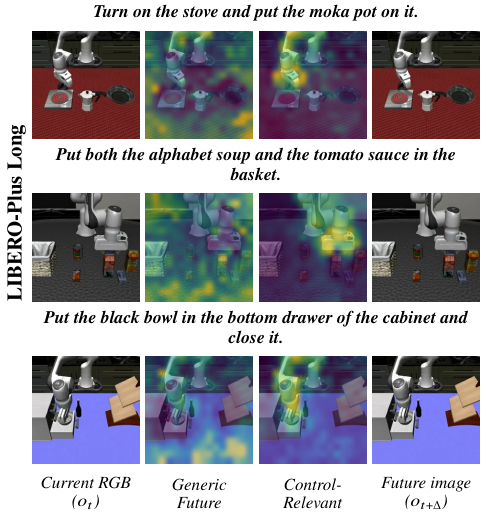}
\caption{
\textbf{Qualitative control-relevant foresight on LIBERO-Plus Long.}
Compared with generic future prediction, \method{}
exhibits stronger spatial responses around robot motion
and interactions with task-relevant objects.
}

  \label{fig:future_visualization}
\end{figure}\begin{figure}[t]
  \centering
  \includegraphics[height=0.58\linewidth,keepaspectratio]{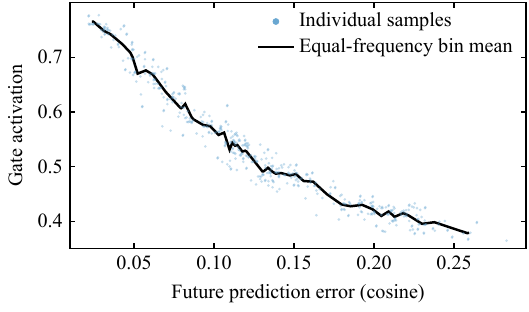}
  \caption{
  \textbf{Relationship between future prediction error and gate activation
  on 512 held-out transitions.} Each point represents a sample,
  and the black curve shows equal-frequency bin averages.
  Gate activation decreases as prediction error increases.
  }
  \label{fig:gate_calibration}
\end{figure}}}

\paragraph{Results.}
As shown in Table~\ref{tab:realworld}, \method{} achieves success rates of $83.3\%$, $76.7\%$, and $66.7\%$ on Single-Stage Placement, Compositional Placement, and Drawer--Bowl Sequence, respectively, yielding an average of $75.6\%$. UniVLA achieves an average success rate of $40.0\%$, while VLA-JEPA remains the strongest baseline at $55.6\%$. Compared with VLA-JEPA, \method{} improves the average success rate by 20.0 percentage points. Notably, the largest improvement of 26.7 points occurs on Drawer--Bowl Sequence, which requires articulated interaction, multi-stage coordination, and repeated object grounding. These results demonstrate the effectiveness of control-conditioned latent foresight and evidence-calibrated action generation for challenging real-world manipulation.

\subsection{Ablation Studies}

\paragraph{Effects of Control-Conditioned Foresight and Evidence Calibration.}
We evaluate five ablation variants on LIBERO-Plus Long to investigate the contributions of predictive foresight, control relevance, and evidence calibration.
(1) \textit{Reactive VLA} removes both future representation prediction and evidence calibration from \method{}, retaining only the VLM and action decoder.
(2) \textit{Generic future features w/o calibration gate} learns generic latent transition tokens from paired observations without control-relevant decoupling or evidence calibration. These tokens condition the same future predictor to reconstruct future DINO representations, with matched feature supervision and training configurations.
(3) \textit{Generic future features} additionally incorporates evidence calibration while retaining generic future prediction.
(4) \textit{\method{} w/o calibration gate} retains control-conditioned future prediction but removes the evidence-calibration gate.
(5) \textit{\method{} w/o $\mathcal{L}_{\mathrm{cal}}$} retains the dynamic gate in Eq.~\eqref{eq:evidence_fusion} but removes the consistency-supervised calibration loss, leaving the gate supervised by the action objective.

As shown in Fig.~\ref{fig:future_coupling}, these variants achieve $39.9\%$, $43.7\%$, $45.6\%$, $50.1\%$, and $52.3\%$ success, respectively, compared with $55.0\%$ for \method{}. Without calibration, generic future prediction improves performance over Reactive VLA by 3.8 percentage points, demonstrating the benefit of predictive foresight. Control-conditioned foresight further improves performance over generic future prediction by 6.4 points without calibration and 9.4 points with calibration, highlighting the importance of control-relevant future representations. The complete evidence-calibrated fusion module improves generic and control-conditioned future prediction by 1.9 and 4.9 points, respectively. Notably, dynamic gating alone improves performance from $50.1\%$ to $52.3\%$, while consistency-supervised calibration further increases success to $55.0\%$ (+2.7 points). These results demonstrate that explicit reliability supervision provides additional benefits beyond input-dependent gating, supporting selective incorporation of predictive evidence into action generation.

\paragraph{Visualization of Control-Relevant Foresight.}
Figure~\ref{fig:future_visualization} compares spatial
activation heatmaps of predicted future representations
across three LIBERO-Plus Long tasks.
While generic future prediction exhibits diffuse responses
across background and control-irrelevant regions,
\method{} concentrates its responses on robot motion
and interactions with task-relevant objects, particularly
around the end effector and manipulated objects.
This spatial distinction is consistently observed across
different manipulation scenarios.
Together with the quantitative ablation results, these
observations provide qualitative evidence
that control-conditioned foresight emphasizes
manipulation-relevant dynamics while suppressing
irrelevant scene variations.

\paragraph{Gate Reliability Analysis.}
We further investigate whether the calibration gate adaptively responds to future prediction quality. As shown in Fig.~\ref{fig:gate_calibration}, we analyze the relationship between mean gate activation and future prediction error across 512 held-out transitions. The results reveal a strong negative correlation (Spearman $\rho=-0.979$), indicating that the gate systematically reduces its activation as prediction error increases. Specifically, the mean gate activation decreases from $0.739$ in the lowest-error group to $0.397$ in the highest-error group. This behavior aligns with our evidence-calibrated fusion design, where reliable future representations receive greater emphasis, while less consistent predictions are suppressed to preserve grounded visual evidence as the primary control pathway. These findings suggest that the learned gate provides adaptive regulation of predictive information rather than indiscriminately incorporating future representations into action generation.

\FloatBarrier

\section{Conclusion}

We presented \method{}, a latent world action model that combines control-conditioned future representation prediction with evidence-calibrated action generation. Extensive simulation and real-world experiments validate its effectiveness in long-horizon manipulation and zero-shot generalization under distribution shifts. Our findings underscore that effective robotic foresight requires not only predicting what matters for control, but also selectively leveraging predictive evidence for action generation.
In the future, as fixed-horizon prediction may not suit different manipulation stages, adaptive foresight could leverage task progress and predictive consistency to dynamically determine when to invoke the world model and how far ahead to predict. This offers a promising direction for efficient and robust long-horizon manipulation.

\section*{Acknowledgements}
This work was supported by the project of the National Natural Science Foundation of China (NSFC) under Grant Nos. 62606500 and 6260020927, and the Natural Science Foundation of Shandong Province under Grant Nos. 2026HWYQ-026 and ZR2026QC1098.

\section*{LLM Usage Statement}
OpenAI's ChatGPT was used for grammatical correction, linguistic refinement, and improving manuscript clarity. It also supported layout adjustments to selected figures using pre-existing graphical elements. The authors independently selected and verified all references and retained full control over experimental design, data analysis, and scientific interpretation. All AI-assisted textual and visual revisions were reviewed and verified by the authors. The authors assume full responsibility for the scientific content, experimental results, and claims presented in this work.

{
    \small
    \bibliographystyle{ieeenat_fullname}
    \bibliography{latentvla_refs}
}

\end{document}